\documentclass[11pt]{article}
\usepackage[preprint]{acl}
\usepackage{times,latexsym}
\usepackage[T1]{fontenc}
\usepackage[utf8]{inputenc}
\usepackage{microtype}
\usepackage{amsmath,amssymb,booktabs,array,multirow,graphicx,xcolor}
\usepackage{url}
\newcommand{\SP}{\operatorname{SP}}
\newcommand{\CV}{\operatorname{CV}}
\newcommand{\kl}{K_{-}}
\newcommand{\km}{K_{0}}
\newcommand{\kh}{K_{+}}
\newcommand{\spL}{S^L_\ell}
\newcommand{\spE}{S^E_{\ell e}}

\newcommand{\ts}{\small\setlength{\tabcolsep}{4pt}\renewcommand{\arraystretch}{1.07}}
\title{Where Should Capacity Go? Rethinking Channel Pruning in Mixture-of-Experts Language Models}
\author{Xinpei Gao \\
  University of Science and Technology of China (USTC)}
\hypersetup{
  pdfauthor={Xinpei Gao},
  pdftitle={Where Should Capacity Go? Rethinking Channel Pruning in Mixture-of-Experts Language Models}
}
\begin{document}
\maketitle
\begin{abstract}
Intra-expert channel pruning reduces memory consumption and per-token computation in mixture-of-experts (MoE) language models while preserving the pretrained router and all experts. However, existing methods often adopt uniform expert widths or couple capacity allocation with calibration statistics, leaving underexplored how capacity should be distributed under an exact global pruning budget. We propose HARP, a framework that decouples capacity allocation from channel selection to preserve cross-task performance. Its calibration-free Hierarchical Capacity Allocator (HCA) derives layer and expert priorities from pretrained weight concentration and assigns three hardware-aligned width tiers under an exact global budget. HCA accommodates existing channel scorers and supports efficient grouped matrix multiplication on GPUs. Across three MoE models and eight benchmarks, replacing uniform allocation with HCA improves mean retained performance (MRP) by 9.2--15.9 percentage points across three scorers on Qwen3 and Qwen3.6 at 50\% pruning. At fixed layer budgets and width distributions, WikiText-2 routing frequency yields lower held-out text KL divergence but trails HARP in mean math and code accuracy by 26.1 points on Qwen3 and 33.9 on Qwen3.6. Optional SP rank anchoring further improves MRP in 46 of 48 calibration settings. On a single NVIDIA H20, HARP saves 27--30\,GiB and delivers $1.13$--$1.26\times$ prefill and $1.02$--$1.21\times$ end-to-end speedups across batch sizes \mbox{1--16}.
\end{abstract}

\section{Introduction}
\label{sec:intro}

\begin{figure}[!t]
\centering
\includegraphics[width=.98\columnwidth]{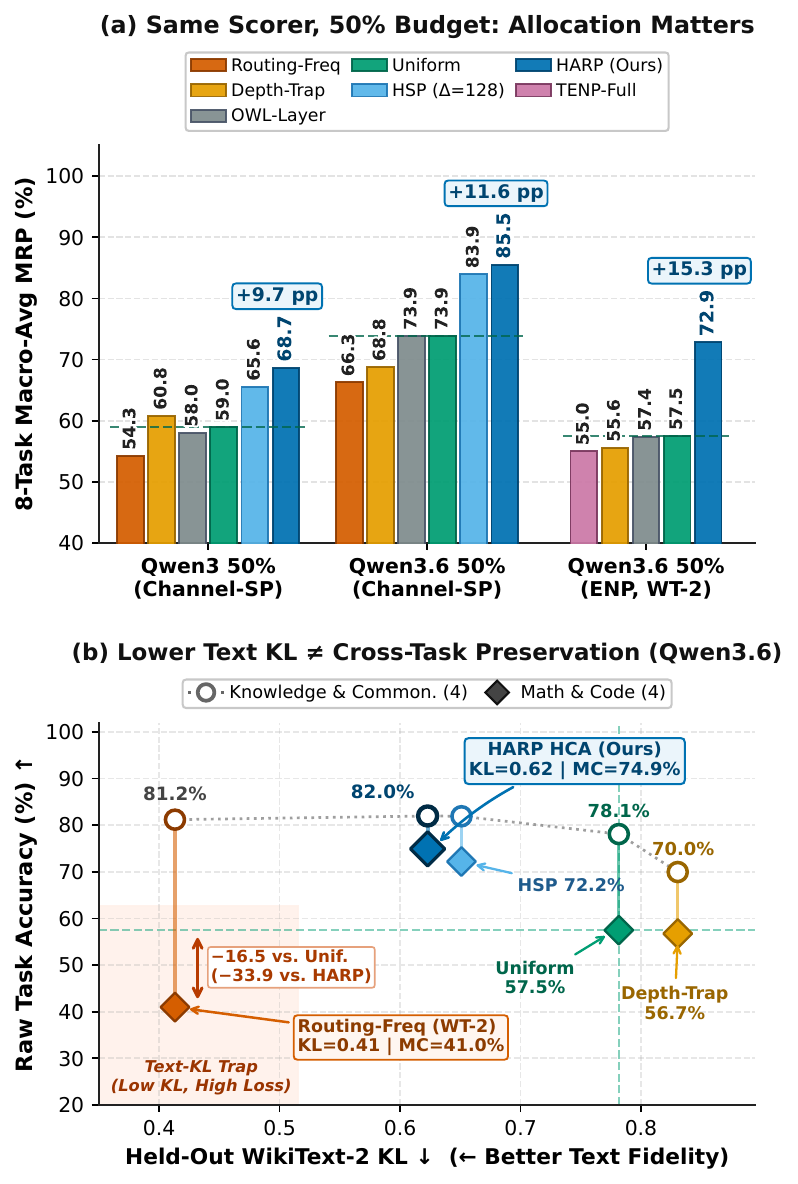}
\caption{\textbf{Capacity allocation at 50\% pruning.} (a) MRP by allocation strategy for each channel scorer. Dashed lines mark uniform allocation. (b) Held-out text KL divergence versus mean accuracy on Qwen3.6 with Channel-SP. Open circles denote four knowledge and commonsense tasks, filled diamonds four mathematics and code tasks.}
\label{fig:placement}
\end{figure}

Mixture-of-Experts (MoE) architectures scale model capacity through sparse activation \citep{shazeer2017outrageously,fedus2021switch}. However, keeping all routed experts in GPU memory remains a major bottleneck for single-GPU serving and long-context inference. Among one-shot post-training structured pruning methods, whole-expert pruning, such as REAP \citep{lasby2025reap} and AIMER \citep{aimer2026}, reduces the number of resident experts at the risk of losing domain-specific capabilities. It also offers limited prefill speedups at larger batch sizes (Section~\ref{sec:hardware}). \textbf{Intra-expert channel pruning}, in contrast, preserves the pretrained router and the entire expert pool while reducing both weight memory and per-token computation by narrowing the intermediate dimensions of individual experts.

\textbf{Given an exact global channel budget, how should capacity be distributed across layers and experts?} Structured Wanda and uniform ENP typically retain the same width for every expert, overlooking differences both across and within layers. Across the three settings in Figure~\ref{fig:placement}(a), hierarchical allocation improves mean retained performance (MRP) over uniform widths by 9.7--15.3 percentage points at 50\% pruning.

The choice of allocation signal matters. On Qwen3.6, Routing-Freq assigns more channels to experts selected more often on WikiText-2. It achieves the lowest held-out text KL divergence from the unpruned model (0.41 vs.\ 0.62 for HARP) and nearly matches HARP on knowledge and commonsense tasks (81.2\% vs.\ 82.0\%). Yet on mathematics and code tasks, its mean accuracy falls to 41.0\%, trailing uniform allocation by 16.5 percentage points and HARP by 33.9 points (Figure~\ref{fig:placement}(b)). Binary protection methods such as TENP \citep{he2026tenp} keep selected experts at full width, potentially leaving too little capacity for other specialists. When the downstream task distribution is unknown, deriving allocation priorities \textbf{independently of calibration data} can reduce sensitivity to domain mismatch. We also \textbf{bound expert widths} to limit how much capacity any expert can lose.

Heterogeneous channel pruning also poses two practical challenges. On the hardware side, arbitrary expert widths can fragment grouped matrix multiplication (grouped GEMM) across many kernels and increase scheduling overhead, limiting inference speedups. MRP can vary by up to 49.9 percentage points across calibration corpora (Figure~\ref{fig:corpora}). Ranking channels by weight magnitude alone (Channel-RMS) can underperform random pruning (Table~\ref{tab:main}).

Building on AIMER's weight-concentration criterion \citep{aimer2026}, we investigate how structural importance can guide capacity redistribution when all routed experts must be preserved. We propose \textbf{HARP} (Hierarchical Adaptive Redistribution for Pruning), which decouples \emph{capacity allocation} from \emph{channel selection}. Its core is a \textbf{Hierarchical Capacity Allocator (HCA)}. HCA derives layer and expert priorities directly from pretrained weights without calibration. It distributes capacity across layers using a power law and assigns each expert within a layer to one of \textbf{three bounded, hardware-aligned width tiers}, meeting the global budget exactly. These tiers support heterogeneous grouped GEMM (Section~\ref{sec:allocation}). HCA achieves higher MRP than a finer-grained five-tier allocation on all three models at 50\% pruning. Any scorer can then select channels. For calibrated scorers, HARP offers optional, hyperparameter-free \textbf{SP rank anchoring} to stabilize channel rankings across corpora (Section~\ref{sec:selection}).

Our evaluation covers three MoE models from the Qwen and DeepSeek families on eight benchmarks. We make three contributions.
\begin{itemize}
\item[$\bullet$] \textbf{Hierarchical allocation.} HCA works with Channel-SP, WandaStd, and ENP. With Channel-SP, HCA raises MRP over uniform allocation by 9.7--11.6 percentage points on Qwen3 and Qwen3.6 at 50\% pruning.
\item[$\bullet$] \textbf{Cross-task analysis.} Controlled comparisons, expert-group ablations, and priority reversals isolate how width assignments affect task performance. We show that low text KL divergence can mask substantial losses in mathematics and code generation.
\item[$\bullet$] \textbf{Calibration stability and deployment.} SP rank anchoring narrows the cross-corpus MRP range on all three models. On a single NVIDIA H20, three-tier pruning saves 27--30\,GiB of weight memory and speeds up prefill by $1.13$--$1.26\times$ at batch sizes of 1--16.
\end{itemize}

\begin{figure*}[t]
\centering
\includegraphics[width=\textwidth]{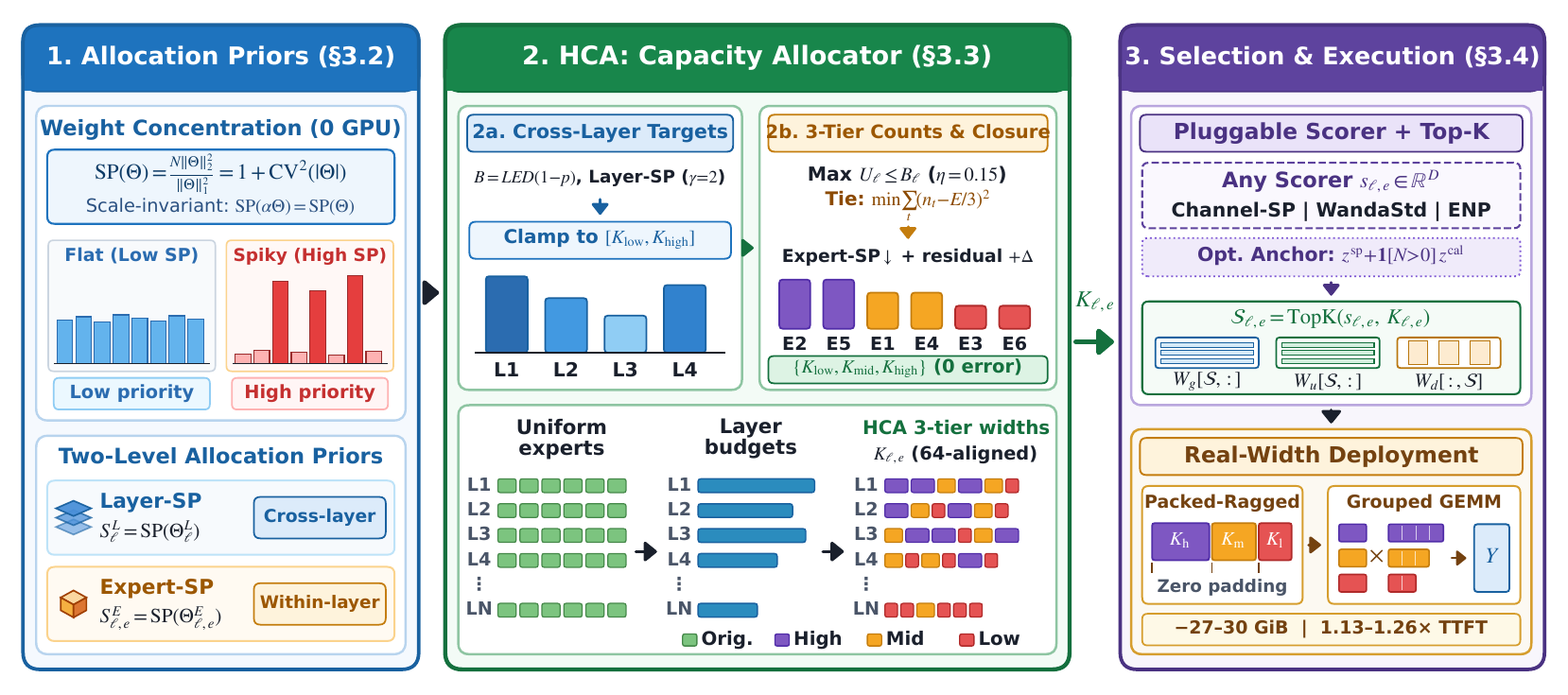}
\caption{\textbf{Overview of HARP.} Weight concentration determines layer and expert priorities (left). HCA assigns three hardware-aligned widths under an exact budget (middle). Channel selection, optional rank anchoring, and execution use these widths (right). The illustrated 64-channel alignment applies to both Qwen models.}
\label{fig:framework}
\end{figure*}

\section{Related Work}
\label{sec:related}

\paragraph{Structured Pruning for MoE Models.}
MoE pruning spans several granularities. MoE-Pruner incorporates routing weights into magnitude-based weight pruning \citep{xie2024moepruner}. Expert-level methods reduce the expert pool through merging \citep{mc} or removal \citep{lu2024experts,lasby2025reap}. Intra-expert channel pruning reduces the intermediate dimensions of individual experts. ENP ranks channels by their projected contributions to expert outputs \citep{he2026tenp}, and MoE-Slimming uses attribution-based channel scores \citep{ding2026coverage}. We also consider a structured adaptation of Wanda \citep{sun2023simple}, denoted WandaStd. We study how many channels each expert should retain while preserving the pretrained router and all experts.

\paragraph{Non-Uniform Capacity Allocation.}
OWL assigns layer-wise sparsity according to activation outlier ratios \citep{yin2023owl}. TENP combines a predefined trapezoidal schedule across layers with calibration-based binary protection within layers, retaining selected experts at full width \citep{he2026tenp}. A simple heuristic allocates more channels to frequently routed experts. MoE-Slimming \citep{ding2026coverage}, estimates channel importance through calibration-based attribution, allocates budgets across layers and experts by maximizing cumulative score coverage, and then redistributes capacity for hardware alignment. MoE-Slimming also uses parameter-efficient recovery fine-tuning after pruning, whereas HARP prunes in one shot without updating the retained weights. HCA derives priorities from pretrained weights alone, without calibration activations or gradients. HCA determines expert widths independently of channel scores, so changing the scorer requires no reallocation. It restricts widths to three predefined, hardware-aligned tiers during allocation, directly controlling the number of distinct widths under an exact global budget.

\paragraph{Calibration-Free Weight Statistics.}
AlphaPruning uses heavy-tailed spectral properties of weight matrices to determine layer-wise sparsity \citep{alpha}. In MoE models, AIMER uses weight magnitude concentration for calibration-free, task-agnostic expert ranking \citep{aimer2026}. HCA extends this idea to hierarchical allocation by converting layer- and expert-level concentration scores into bounded expert widths. Calibration data can substantially affect pruned model performance \citep{bandari2024c4}. Channel-SP serves as HARP's default scorer and can anchor calibrated rankings.

\section{Method}
\label{sec:method}

Figure~\ref{fig:framework} illustrates how HARP separates capacity allocation from channel selection. HARP derives layer and expert priorities from pretrained weights (Section~\ref{sec:sp}). The Hierarchical Capacity Allocator (HCA) converts these priorities into discrete widths under an exact global budget (Section~\ref{sec:allocation}). A pluggable scorer then selects channels for each expert, yielding compact weights for heterogeneous inference (Section~\ref{sec:selection}).

\subsection{Problem Formulation}
\label{sec:budget}
Consider a pretrained MoE with $L$ MoE layers and $E$ routed SwiGLU experts per layer. We leave attention, routers, shared experts, and dense feed-forward layers unchanged. Let $H$ denote the hidden dimension and $D$ the original intermediate width. Each expert has gate and up projections $W_g,W_u\in\mathbb R^{D\times H}$ and a down projection $W_d\in\mathbb R^{H\times D}$. Omitting indices gives
\begin{equation}
\begin{aligned}
m_c(x)&=\operatorname{SiLU}(W_g[c,:]x)\,(W_u[c,:]x),\\
f(x)&=\sum_{c=1}^{D}m_c(x)\,W_d[:,c].
\end{aligned}
\end{equation}
Each channel couples row $c$ of $W_g$ and $W_u$ with column $c$ of $W_d$. Pruning it saves $3H$ weights.

For each expert $(\ell,e)$, pruning determines a width $K_{\ell e}$ and a channel set $\mathcal S_{\ell e}$ of that size. We define the pruning ratio $p$ over routed expert projection weights. With alignment unit $b$, we require
\begin{equation}
\begin{aligned}
\sum_{\ell,e} K_{\ell e}&=(1-p)LED= B_{\mathrm{tot}},\\
K_{\ell e}&\in b\mathbb Z_{>0},\quad b\le K_{\ell e}\le D.
\end{aligned}
\label{eq:budget}
\end{equation}
We use $b=64$ except for DeepSeek-V2-Lite at 25\% pruning, where $b=32$.

Uniform pruning fixes every width at $\km=(1-p)D$, leaving only the channel ranking to determine. HARP separates \emph{how many} channels to retain, determined by HCA, from \emph{which} channels to retain, determined by the scorer.

\subsection{Structural Allocation Priors}
\label{sec:sp}
To keep allocation independent of the calibration corpus, we derive priorities directly from pretrained weights. For a nonzero weight vector $\Theta\in\mathbb R^N$, we measure concentration as
\begin{equation}
 \SP(\Theta)=\frac{N\|\Theta\|_2^2}{\|\Theta\|_1^2}
 =1+\CV^2(|\Theta|),
 \label{eq:sp}
\end{equation}
where $\CV$ is the population standard deviation divided by the mean. The score lies in $[1,N]$ and satisfies $\SP(\alpha\Theta)=\SP(\Theta)$ for $\alpha\ne0$. Higher scores indicate that fewer coordinates account for more of the total weight magnitude. Appendix~\ref{app:concentration} interprets $\SP$ in terms of effective support and fluctuations in retained weight mass under random thinning.

Let $\Theta_{\ell e}$ concatenate the three flattened projections of expert $(\ell,e)$. We compute \textbf{Expert-SP} and \textbf{Layer-SP} at their respective granularities,
\begin{equation}
\begin{aligned}
 \spE &= \SP(\Theta_{\ell e}),\\
 \spL &= \SP\bigl([\Theta_{\ell 1},\ldots,\Theta_{\ell E}]\bigr).
\end{aligned}
\end{equation}
At the expert level, $\spE=\operatorname{AIMER}(\Theta_{\ell e})^{-2}$, where AIMER denotes the normalized norm ratio used for whole-expert ranking \citep{aimer2026}.

\paragraph{Why two granularities?}
Let $\mu_{\ell e}$ denote the mean absolute weight of expert $(\ell,e)$. Since all experts have equal parameter counts, applying Eq.~\ref{eq:sp} to the concatenated weights gives
\begin{equation}
 \spL=\frac{E^{-1}\sum_e\mu_{\ell e}^2 S^E_{\ell e}}
 {(E^{-1}\sum_e\mu_{\ell e})^2}.
\end{equation}
When all $\mu_{\ell e}$ are equal within a layer, Layer-SP reduces to the mean Expert-SP. Rescaling a single expert leaves its Expert-SP unchanged but can alter Layer-SP. Thus, Layer-SP also captures variation in weight magnitudes across experts.

HCA gives higher priority to layers and experts with greater concentration. We test this choice through expert-group interventions and counterfactual priority reversal in Section~\ref{sec:mechanism}.

\subsection{Hierarchical Capacity Allocation}
\label{sec:allocation}
HCA restricts widths to $\mathcal W=\{\kl,\km,\kh\}$, where $\kl=\km-\Delta$ and $\kh=\km+\Delta$. The step $\Delta$ bounds how much capacity each expert can gain or lose relative to uniform pruning. We require $\km$ and $\Delta$ to be positive multiples of $b$ with $b\le\kl<\kh\le D$. We use $\Delta=128$ by default.

\paragraph{Cross-layer budget allocation.}
Starting from $\kl$, we distribute the remaining capacity across layers in proportion to a power of Layer-SP. The target mean width in layer $\ell$ is
\begin{equation}
 \widetilde K_\ell=\kl+
 \Delta\,\frac{L(\spL)^\gamma}{\sum_{j=1}^L(S^L_j)^\gamma}.
 \label{eq:targets}
\end{equation}
The exponent $\gamma$ (default 2) controls sensitivity to score differences. Equal layer scores yield $\widetilde K_\ell=\km$ for every layer, so nearly homogeneous scores give nearly uniform layer budgets.

We cap targets at $\kh$ and redistribute excess to layers with spare capacity in descending Layer-SP order. We fill each layer to $\kh$ in turn. The adjusted targets $T_\ell$ satisfy $\sum_\ell T_\ell=L\km$.

\paragraph{Within-layer tier assignment.}
We process layers by decreasing Layer-SP. Layer $\ell$ has $B_\ell=ET_\ell+r$ channels available, where $r$ is the unused budget carried forward, initially zero. For counts $\mathbf n=(n_+,n_0,n_-)$ summing to $E$, we obtain
\begin{equation}
\begin{aligned}
 U(\mathbf n)&=n_+\kh+n_0\km+n_-\kl\\
 &=E\km+\Delta(n_+-n_-).
\end{aligned}
\end{equation}
We maximize $U(\mathbf n)\le B_\ell$ over integer counts with $n_t\ge\lfloor\eta E\rfloor$ for each tier ($\eta=0.15$ by default). If infeasible, we relax the lower bound to zero.

Only $n_+-n_-$ determines the budget used. To preserve width heterogeneity even near the uniform mean, we favor balanced populations among tied solutions by minimizing
\begin{equation}
 V(\mathbf n)=\sum_{t\in\{+,0,-\}}(n_t-E/3)^2.
\end{equation}
Remaining ties favor smaller $n_+$, then smaller $n_0$. In descending Expert-SP order, we assign $\kh$ to the first $n_+$ experts, $\km$ to the next $n_0$, and $\kl$ to the rest. We carry $B_\ell-U(\mathbf n)$ to the next layer. All score rankings break ties by smaller index.

\begin{figure}[t]
\hrule
\smallskip
{\small
\textbf{Algorithm 1}\quad Hierarchical capacity allocation\par
\smallskip
\textbf{Inputs}\quad Layer and expert scores, $\km,\Delta,\gamma,\eta$.\par
\textbf{Output}\quad Integer widths $K$ satisfying Eq.~\ref{eq:budget}.\par
\smallskip
\begin{tabular}{@{}r@{\hspace{.55em}}p{.90\linewidth}@{}}
1 & Sort layers by decreasing Layer-SP to obtain $\pi$.\\
2 & Compute and bound targets $T$ via Eq.~\ref{eq:targets} and redistribute the clipped mass. Set $r\gets0$.\\
3 & \textbf{for} $\ell$ in $\pi$ \textbf{do}\\
4 & \quad $B_\ell\gets E T_\ell + r$.\\
5 & \quad Find feasible counts maximizing $U$, then minimizing $V$, as in Section~\ref{sec:allocation}.\\
6 & \quad Sort experts by decreasing Expert-SP.\\
7 & \quad Assign $\kh,\km,\kl$ in blocks of $n_+,n_0,n_-$.\\
8 & \quad $r\gets B_\ell-U(n)$.\\
9 & $q\gets(LE\km-\sum_{\ell,e}K_{\ell e})/\Delta$.\\
10 & Visit experts below $\kh$ in layer order $\pi$, then by expert priority within each layer. Increase the first $q$ widths by $\Delta$ each.\\
11 & \textbf{return} $K$.
\end{tabular}\par}
\smallskip\hrule
\end{figure}

\paragraph{Exact budget closure.}
Let $N_-$ and $N_+$ count narrow and wide experts across all layers. Because each layer spends at most its available budget, the final remainder $M=B_{\mathrm{tot}}-\sum_{\ell,e}K_{\ell e}$ is nonnegative. The symmetric tiers imply
\[
 M/\Delta=N_--N_+\le N_-.
\]
Thus, $M/\Delta$ is an integer and at least that many experts can gain one tier. We promote the first $M/\Delta$ experts below $\kh$ in descending layer priority and then expert priority within each layer. This satisfies Eq.~\ref{eq:budget} exactly. Algorithm~1 summarizes HCA, and Appendix~\ref{app:allocation} gives a numerical example.

\subsection{Pluggable Channel Selection~and~Execution}
\label{sec:selection}
Given scores $s_{\ell e}\in\mathbb R^D$, we retain the indices $\mathcal S_{\ell e}=\operatorname{TopK}(s_{\ell e},K_{\ell e})$. These indices select rows of $W_g,W_u$ and the corresponding columns of $W_d$.

\paragraph{Default Channel-SP.}
For each channel $c$, we apply Eq.~\ref{eq:sp} to its $3H$ coupled weights,
\begin{equation}
 s_c^{\mathrm{SP}}=\SP\bigl([W_g[c,:], W_u[c,:], W_d[:,c]^\top]\bigr).
\end{equation}
The default HARP configuration combines HCA with Channel-SP and runs entirely on a CPU without calibration data. External scorers such as WandaStd and ENP can replace Channel-SP without changing any allocated width.

\paragraph{Optional SP rank anchoring.}
To combine rankings without fitting a mixing coefficient, let $r_c^a$ be the zero-based position of channel $c$ in descending ranking $a$. We normalize ranks as $z_c^a=1-r_c^a/(D-1)$. For an expert receiving $N_{\ell e}$ calibration tokens, the fused score is
\begin{equation}
 s_c^{\mathrm{anchor}}=z_c^{\mathrm{SP}}+
 \mathbf{1}[N_{\ell e}>0]\,z_c^{\mathrm{cal}} .
 \label{eq:anchor}
\end{equation}
For visited experts, this gives the same ordering as averaging the two normalized scores. Both anchored and unanchored calibration-based scorers fall back to Channel-SP for unvisited experts.

\paragraph{Real-width execution.}
HARP stores experts at their assigned widths without padding. Packed-ragged grouped GEMM processes different widths in one operation. Uniform-shape backends group experts by tier for at most three calls per layer. We test the packed backend on one H20 (Section~\ref{sec:hardware}).

\section{Experiments}
\label{sec:exp}

\subsection{Experimental Setup}
\label{sec:setup}
\paragraph{Models and Pruning Budgets.}
We evaluate three fine-grained SwiGLU MoE models from two families (Appendix~\ref{app:hardware}): Qwen3-30B-A3B-Instruct-2507 \citep{qwen2025qwen3}, Qwen3.6-35B-A3B\footnote{\url{https://huggingface.co/Qwen/Qwen3.6-35B-A3B}} and DeepSeek-V2-Lite-Chat \citep{deepseek2024v2}. We prune 25\% or 50\% of routed expert parameters in one pass without retraining.

\begin{table*}[t]
\centering
\small
\setlength{\tabcolsep}{2pt}
\newcommand{\mrprange}[1]{{\fontsize{8}{9}\selectfont [#1]}}
\begin{tabular*}{\textwidth}{@{\extracolsep{\fill}}ll*{6}{c}@{}}
\toprule
\multirow{2}{*}{Scorer / Ref.} & \multirow{2}{*}{Allocation} & \multicolumn{2}{c}{Qwen3} & \multicolumn{2}{c}{Qwen3.6} & \multicolumn{2}{c}{DeepSeek}\\
\cmidrule(lr){3-4}\cmidrule(lr){5-6}\cmidrule(l){7-8}
& & 25\% & 50\% & 25\% & 50\% & 25\% & 50\%\\
\midrule
Unpruned & --- & 100.0 & 100.0 & 100.0 & 100.0 & 100.0 & 100.0\\
Random & Uniform & 87.8 & 46.1 & 92.0 & 57.5 & 61.7 & 0.2\\
Channel-RMS & Uniform & 77.5 & 26.6 & 89.9 & 55.5 & 8.6 & 5.7\\
REAP & Expert drop & 87.1 & 65.0 & 78.8 & 64.3 & 26.7 & 23.4\\
AIMER & Expert drop & 95.4 & 71.8 & 97.6 & 72.4 & 64.0 & 23.7\\
\midrule
\multirow{3}{*}{Channel-SP} & Uniform (CSP) & 91.9 & 59.0 & 94.0 & 73.9 & 65.8 & 37.2\\
 & HSP & \textbf{94.7} & 65.6 & \textbf{96.6} & 83.9 & 67.5 & 36.4\\
 & HCA (HARP) & 94.2$^{\ddagger}$ & \textbf{68.7}$^{\ddagger}$ & 96.5$^{\ddagger}$ & \textbf{85.5}$^{\ddagger}$ & \textbf{68.5}$^{\dagger}$ & \textbf{37.6}\\
\midrule
\multirow{6}{*}{WandaStd} & Uniform & 89.1 & 55.7 & 91.6 & 62.7 & 49.4 & 15.3\\
 & & \mrprange{87.2--92.9} & \mrprange{38.7--70.2} & \mrprange{88.8--94.8} & \mrprange{54.2--69.9} & \mrprange{13.8--63.7} & \mrprange{0.4--32.4}\\
 & HCA & 93.2 & 64.9 & 96.5 & 77.7 & 55.4 & 17.1\\
 & & \mrprange{91.7--93.9} & \mrprange{52.6--74.4} & \mrprange{95.6--97.2} & \mrprange{70.2--84.0} & \mrprange{24.9--69.7} & \mrprange{1.4--36.8}\\
 & HCA + Anchor & \textbf{94.4} & \textbf{72.0} & \textbf{96.8} & \textbf{81.7} & \textbf{72.7} & \textbf{35.6}\\
 & & \mrprange{94.3--94.6} & \mrprange{67.5--77.4} & \mrprange{96.3--97.2} & \mrprange{74.9--87.9} & \mrprange{69.5--76.3} & \mrprange{20.6--41.6}\\
\midrule
\multirow{6}{*}{ENP} & Uniform & 89.3 & 55.8 & 91.8 & 60.6 & 60.4 & 20.9\\
 & & \mrprange{86.2--92.1} & \mrprange{43.0--66.4} & \mrprange{90.6--93.7} & \mrprange{52.0--68.8} & \mrprange{56.9--62.3} & \mrprange{3.9--36.8}\\
 & HCA & 93.1 & 65.1 & 96.5 & 76.5 & 61.9 & 21.9\\
 & & \mrprange{92.3--93.8} & \mrprange{56.9--72.9} & \mrprange{95.9--97.5} & \mrprange{66.7--84.8} & \mrprange{55.7--65.8} & \mrprange{5.3--38.3}\\
 & HCA + Anchor & \textbf{94.1} & \textbf{70.1} & \textbf{96.9} & \textbf{83.6} & \textbf{68.3} & \textbf{36.7}\\
 & & \mrprange{93.5--94.4} & \mrprange{65.5--74.7} & \mrprange{96.2--97.9} & \mrprange{77.1--87.4} & \mrprange{66.2--69.3} & \mrprange{35.0--39.4}\\
\bottomrule
\end{tabular*}
\caption{\textbf{Eight-task MRP (\%).} WandaStd and ENP show four-corpus means and [min--max]. REAP uses WikiText-2. HSP and HCA use $\Delta=128$. Bold marks the best result per scorer and column. For Channel-SP, $^{\dagger}$ and $^{\ddagger}$ mark $p<0.05$ and $p<0.001$ vs.\ CSP (paired bootstrap).}
\label{tab:main}
\end{table*}

\paragraph{Evaluation Protocol and Metrics.}
Each configuration runs once on all 31,382 validation or test examples. We assess knowledge and commonsense on ARC \citep{clark2018arc}, HellaSwag \citep{zellers2019hellaswag}, WinoGrande \citep{sakaguchi2019winogrande}, and MMLU \citep{hendrycks2020mmlu}, pooling ARC-Easy and ARC-Challenge. We use GSM8K \citep{cobbe2021gsm8k} and MATH-500 \citep{hendrycks2021math} for mathematics, and HumanEval \citep{chen2021code} and MBPP \citep{austin2021program} for code generation. We run EvalScope \citep{evalscope_2024} with greedy vLLM decoding \citep{kwon2023paged} (temperature 0, seed 42).

Mean retained performance (MRP) averages each task's pruned score as a percentage of its unpruned score. For key comparisons, we report $\Delta\mathrm{MRP}$, 95\% confidence intervals, and two-sided empirical $p$-values from 10,000 paired bootstrap resamples stratified by task (seed 42, Appendix~\ref{app:ci}).

On WikiText-2 test and a disjoint C4 subset, we measure perplexity, top-1 prediction agreement, and KL divergence from the unpruned model. For KL, we keep the teacher's top 128 tokens and pool the tail mass (Appendix~\ref{app:grid}).

\paragraph{Baselines and Calibration.}
We compare whole-expert pruning (REAP and AIMER) with channel pruning using Random, Channel-RMS, Channel-SP, WandaStd, or ENP. CSP uses Channel-SP at uniform width. HSP keeps equal layer budgets and assigns three widths by Expert-SP. We test OWL-Layer, Depth-Trap, Routing-Freq, and five-tier HARP-Cont-Rank under matched budgets. We reproduce two TENP variants \citep{he2026tenp} at 50\% pruning with WikiText-2 calibration. TENP-Binary uses uniform layer budgets and TENP-Full adds the trapezoidal schedule (Appendix~\ref{app:allocation}).

WandaStd scores channel $c$ by $\|W_d[:,c]\|_2\operatorname{RMS}(m_c)$ over routed tokens. We calibrate WandaStd and ENP separately on WikiText-2 \citep{merity2016pointer}, C4 \citep{c4}, MetaMath \citep{metamath}, and CodeAlpaca,\footnote{\url{https://github.com/sahil280114/codealpaca}} using 128 sequences of 2,048 tokens per corpus. We report cross-corpus means and ranges. We calibrate REAP on WikiText-2 alone.

\subsection{Overall Effectiveness Across Models~and~Scorers}
\label{sec:overall}

Without rank anchoring, HCA achieves higher mean MRP than uniform allocation in all 18 settings, including all 12 evaluated across four calibration corpora (Table~\ref{tab:main}). At 50\% pruning, HCA improves MRP on both Qwen models across all three scorers by \textbf{9.2 to 15.9 percentage points}. Both gains with Channel-SP are statistically significant ($p<0.001$, Appendix~\ref{app:ci}).

At 50\% pruning, assigning widths by Expert-SP within each layer (HSP, $\Delta=128$) improves MRP over uniform allocation by 6.6 and 10.1 percentage points on Qwen3 and Qwen3.6, respectively. Full HCA further improves over HSP by \textbf{3.1 and 1.6 percentage points}, respectively (both $p<0.01$). Most of this gain comes from math and code, with HumanEval up 6.7 points on both models (Appendix~\ref{app:tasks}).

At 50\% pruning on both Qwen models, REAP calibrated on WikiText-2 retains more performance on knowledge and commonsense than on mathematics and code (Table~\ref{tab:qwentasks}). At the same budget, calibration-free HARP exceeds AIMER by 13.1 and 13.9 MRP points on Qwen3.6 and DeepSeek, respectively, while trailing it by 3.1 points on Qwen3. At batch size four, HARP also reduces end-to-end latency relative to AIMER on both Qwen models (Section~\ref{sec:hardware}).

\begin{table}[!t]
\centering
\fontsize{7.5}{9}\selectfont
\setlength{\tabcolsep}{1pt}
\begin{tabular*}{\columnwidth}{@{\extracolsep{\fill}}lrrr@{\hspace{6pt}}lrrr@{}}
\multicolumn{4}{c}{\textbf{(a) Channel-SP}} & \multicolumn{4}{c}{\textbf{(b) WikiText-2}}\\
\cmidrule(r){1-4}\cmidrule(l){5-8}
 & Q3 & Q3.6 & DS & & \multicolumn{2}{c}{Q3.6} & Q3\\
Method & \multicolumn{3}{c}{Channel-SP} & Method & ENP & Wanda & ENP\\
\cmidrule(r){1-4}\cmidrule(l){5-8}
Unif. & 58.96 & 73.88 & 37.23 & Unif. & 57.50 & 58.83 & 49.17\\
\cmidrule(r){1-4}\cmidrule(l){5-8}
OWL & --0.93 & +0.02 & \textbf{+0.70} & OWL & --0.12 & +0.69 & +0.16\\
Depth & +1.84 & --5.10 & --1.97 & Depth & --1.91 & +2.90 & +0.14\\
HSP & +6.59 & +10.06 & --0.81 & Binary & --10.83 & --19.91 & +0.34\\
Freq. & --4.69 & --7.59 & --1.68 & Full & --2.48 & --1.52 & --0.93\\
5-tier & +8.07 & +9.08 & --0.45 &  & & & \\
\textbf{HCA} & \textbf{+9.72}\raisebox{2pt}{\fontsize{6}{6}\selectfont$\ddagger$} & \textbf{+11.62}\raisebox{2pt}{\fontsize{6}{6}\selectfont$\ddagger$} & +0.36 & \textbf{HCA} & \textbf{+15.35} & \textbf{+16.29} & \textbf{+10.80}\\
\cmidrule(r){1-4}\cmidrule(l){5-8}
\end{tabular*}
\caption{\textbf{Allocation at 50\% pruning.} Uniform MRP (\%) and changes in percentage points. Q3, Q3.6 and DS denote Qwen3, Qwen3.6 and DeepSeek. Freq.\ uses WikiText-2. Binary and Full are TENP reproductions. $^{\ddagger}$ indicates $p<0.001$ vs.\ Uniform in (a).}
\label{tab:control}
\end{table}

\subsection{Effect of Capacity Allocation}
\label{sec:controls}

At 50\% pruning with Channel-SP fixed, OWL-Layer and Depth-Trap yield inconsistent gains over uniform widths (Table~\ref{tab:control}(a)). HCA gains 9.7 and 11.6 points on the two Qwen models but only 0.36 on DeepSeek. Routing-Freq keeps HCA's layer budgets and tier counts but ranks experts by WikiText-2 routing frequency. It trails uniform pruning on all three models, with a 19.2-point gap to HCA on Qwen3.6.

At 50\% pruning, TENP-Binary preserves 25\% of experts at full width, leaving the remaining experts with one third of their original width on average. HCA instead bounds the width adjustment for every expert. With ENP and WandaStd calibrated on WikiText-2, HCA outperforms both layer-wise allocation and binary expert protection, exceeding our reproduction of TENP-Full by 11.7--17.8 percentage points (Table~\ref{tab:control}(b), $p<0.001$). On Qwen3.6, TENP-Full achieves only 0.61\% HumanEval accuracy with ENP and 4.27\% with WandaStd.

HCA outperforms five-tier HARP-Cont-Rank by 1.64 and 2.54 percentage points on Qwen3 and Qwen3.6, respectively (both $p<0.01$). Increasing $\Delta$ from 64 to 128 improves all 12 held-out measurements on WikiText-2 and C4, with little sensitivity to $\gamma$ and $\eta$ (Appendix~\ref{app:grid}).

\subsection{Understanding the Allocation Gains}
\label{sec:mechanism}

\begin{figure}[t]
\centering
\includegraphics[width=\columnwidth]{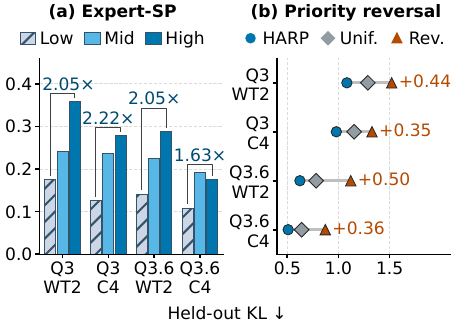}
\caption{\textbf{Expert priority interventions.} (a) Held-out KL after halving the width of the low, middle, or high Expert-SP group in each layer. Brackets show high-to-low ratios. (b) Reversing expert rankings preserves layer budgets and tier counts. Labels show KL increases over HARP.}
\label{fig:interventions}
\end{figure}

With Channel-SP fixed on both Qwen models, pruning the top third of experts by Expert-SP induces $1.63$--$2.22$ times the held-out KL divergence of pruning the bottom third (Figure~\ref{fig:interventions}(a)). Reversing expert rankings at fixed layer budgets and tier counts raises KL by 0.35--0.50 over HARP. Uniform pruning falls between HARP and the reversed ranking in all four cases (Figure~\ref{fig:interventions}(b)). Expert-SP correlates with the within-expert CV of Channel-SP ($\rho=0.73$--$0.80$). With each layer's width distribution fixed, HARP achieves 85.50\% MRP on Qwen3.6 at 50\% pruning, compared with $68.45 \pm 6.03$\% for random assignments and 43.80\% for reversed Expert-SP (Appendix~\ref{app:assignment}). All three shuffles trail Uniform (73.88\% MRP) and lose to HARP on all eight tasks.

Routing-Freq, based on WikiText-2 token counts, achieves the lowest held-out text KL (Figure~\ref{fig:placement}(b)). On WikiText-2, pruning the most frequently routed third of experts induces roughly 19--30 times the KL divergence of pruning the least frequent third (Table~\ref{tab:fullkl}). HARP and Routing-Freq differ by less than one percentage point in mean raw accuracy across four knowledge and commonsense tasks. Across four math and code tasks, HARP leads by \textbf{26.10 points} on Qwen3 (95\% CI [23.63, 28.64]) and \textbf{33.94 points} on Qwen3.6 (95\% CI [31.41, 36.48], Table~\ref{tab:fulltaskgroups}). On WikiText-2, routing frequency correlates strongly with TENP's expert importance scores (median $\rho=0.98$) but weakly with Expert-SP ($\rho=0.24$--$0.31$). Domain-specific calibration data may be unavailable at pruning time.

Layer-SP ranks the first and last MoE layers highest on both Qwen models. On Qwen3, pruning them separately yields 2.3 and 7.4 times the median layer-wise KL, respectively (Appendix~\ref{app:diagnostics}). On DeepSeek, Layer-SP varies little ($\mathrm{CV}=0.0023$), yielding nearly uniform budgets. At 50\% pruning, doubling $\Delta$ from 128 to 256 changes DeepSeek MRP by just $+0.05$ points (95\% CI $[-1.54,1.65]$, Appendix~\ref{app:grid}).

\subsection{Calibration and SP Rank Anchoring}
\label{sec:anchor}
\begin{figure}[t]
\centering
\includegraphics[width=\linewidth]{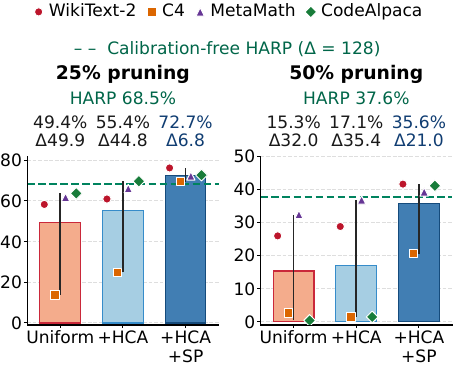}
\caption{DeepSeek with WandaStd at 25\% and 50\% pruning. Bars show mean MRP (\%) across four corpora (dots). Whiskers span the observed range.}
\label{fig:corpora}
\end{figure}

Even with HCA, WandaStd's MRP on DeepSeek spans 35.4 percentage points across calibration corpora at 50\% pruning. Adding SP rank anchoring improves MRP in \textbf{46 of 48} settings across the three models (24/24 for ENP and 22/24 for WandaStd). At 25\% pruning on DeepSeek, C4-calibrated WandaStd achieves 13.8\% MRP with uniform widths, 24.9\% with HCA and 69.5\% with anchored HCA. The cross-corpus range falls from 49.9 to 6.8 points (Figure~\ref{fig:corpora}, with all three models in Figure~\ref{fig:corpora-full}).

Anchoring also stabilizes channel selection (Appendix~\ref{app:corpus}, Table~\ref{tab:overlap}). On DeepSeek, the mean pairwise Jaccard similarity of WandaStd's top-half channel sets rises from 0.351, close to random selection (0.333), to 0.513. Gains range from 0.15 to 0.16 across models. Calibration-free HARP remains a strong default, outperforming both anchored scorers in mean MRP on Qwen3.6 and DeepSeek at 50\% pruning. Individual calibration corpora can nevertheless yield higher retention. On Qwen3.6, for example, anchored WandaStd reaches 87.9\% with CodeAlpaca, compared with 85.5\% for calibration-free HARP. Anchoring thus reduces sensitivity to corpus choice.

\subsection{Inference Efficiency on Real Hardware}
\label{sec:hardware}
\begin{figure}[t]
\centering
\includegraphics[width=\linewidth]{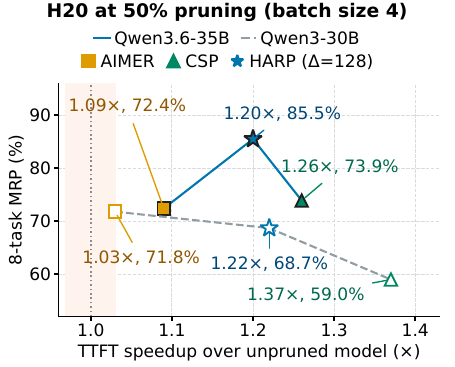}
\caption{MRP and TTFT speedup over the unpruned model at 50\% pruning on one H20 (batch size 4). Uniform uses Channel-SP with equal expert widths.}
\label{fig:speed}
\end{figure}

We benchmark both Qwen models in vLLM on one NVIDIA H20 (96\,GiB) with 2,048 input and 128 output tokens. HARP physically slices weights into three widths ($\Delta=128$) aligned to multiples of 64 channels for packed grouped GEMM. We report medians over 30 runs after 20 warm-up iterations (Appendix~\ref{app:hardware}, Table~\ref{tab:latency}).

At 50\% pruning, HARP frees \textbf{27--30\,GiB} of weight memory and speeds up time to first token (TTFT) by $\mathbf{1.13}$--$\mathbf{1.26}\times$ across batch sizes 1--16. AIMER achieves $1.01$--$1.09\times$ TTFT speedups at batch sizes of four or more. Uniform pruning further reduces TTFT but trails HARP by 9.7--11.6 MRP points (Figure~\ref{fig:speed}). Across all ten configurations, HARP achieves median end-to-end speedups of $1.09$--$1.21\times$ on Qwen3 and $1.02$--$1.19\times$ on Qwen3.6 relative to the unpruned models.

\section{Conclusion}
HARP uses pretrained weight concentration to decide how many channels each expert retains, leaving the choice of channels to a separate scorer. Its hierarchical allocator assigns three hardware-aligned widths while meeting the global pruning budget exactly. Even with the same widths available in each layer, the choice of which experts receive more channels matters. On Qwen3.6 at 50\% pruning, Expert-SP outperforms random assignment by 17.1 MRP points. On both Qwen models, allocation by WikiText-2 routing frequency yields lower held-out text KL divergence than HARP but substantially lower accuracy on mathematics and code tasks. Text fidelity alone can thus mask losses in downstream capabilities.

At 50\% pruning, HCA improves MRP over uniform widths by 9.2--15.9 points across three scorers on the Qwen models, with smaller gains on DeepSeek. For calibrated scorers, SP rank anchoring reduces sensitivity to the calibration corpus. Uniform widths give the fastest prefill on both Qwen models, while HARP preserves more task accuracy. Relative to the unpruned models, HARP saves 27--30\,GiB and delivers $1.02$--$1.21\times$ end-to-end speedups on one NVIDIA H20.

\label{maintextend}
\section*{Limitations}
\paragraph{Model scale and architecture.}
Our experiments cover three fine-grained SwiGLU MoE models from two families. We have yet to evaluate models with tens of billions of active parameters or activations other than SwiGLU. The gains from HCA's cross-layer allocation depend on how much layers differ. When layer statistics vary little, as in DeepSeek-V2-Lite, water-filling yields nearly uniform layer budgets.

\paragraph{Concurrent decoding and combined compression.}
Our latency measurements cover one GPU type (NVIDIA H20) and a fixed workload of 2,048 input and 128 output tokens per request. We focus on training-free, one-shot structured pruning. Future work could combine HCA with lightweight recovery fine-tuning or low-bit quantization.

\paragraph{Language coverage and baseline reproduction.}
Our evaluation focuses on eight English benchmarks covering reasoning, commonsense, mathematics, and code. Multilingual and long-context generation remain to be evaluated. For recent baselines such as TENP whose full heterogeneous allocation code was unavailable at the time of our experiments, we reproduced the methods from public descriptions under the same exact pruning budget. Future comparisons can use the official implementations once available.

\bibliography{references}
\clearpage
\appendix
\makeatletter
\newcommand{\appendixTableSetup}{\centering\def\@captype{table}}
\newcommand{\appendixFigureSetup}{\centering\def\@captype{figure}}
\begingroup
\ifdefined\patchcmd
\patchcmd{\@combinedblfloats}
  {\vskip \dbltextfloatsep \unvbox\@outputbox}
  {}{}{\PackageWarning{appendix}{Could not change table placement}}
\patchcmd{\@combinedblfloats}
  {\unvbox\@tempboxa}
  {\unvbox\@outputbox\vskip\dbltextfloatsep\unvbox\@tempboxa}
  {}{\PackageWarning{appendix}{Could not move table}}
\fi
\makeatother
\twocolumn[{
{\appendixTableSetup
\centering\ts\setlength{\tabcolsep}{1.6pt}
\begin{tabular*}{\textwidth}{@{\extracolsep{\fill}}l*{11}{r}@{}}
\toprule
&\multicolumn{5}{c}{Knowledge and commonsense}&\multicolumn{5}{c}{Mathematics and code}&\\
\cmidrule(lr){2-6}\cmidrule(lr){7-11}
Method & ARC & HS & WG & MMLU & Mean & GSM & M500 & HE & MBPP & Mean & MRP\\

\midrule\multicolumn{12}{l}{\textit{Qwen3, Channel-SP with Dense and REAP references}}\\
Dense & 97.35 & 87.09 & 75.37 & 85.52 & 86.33 & 94.92 & 89.20 & 95.12 & 78.80 & 89.51 & 100.00\\
REAP & 93.88 & 76.40 & 59.83 & 67.41 & 74.38 & 93.63 & 56.80 & 4.27 & 8.80 & 40.88 & 65.04\\
Uniform & 80.55 & 53.75 & 51.62 & 57.67 & 60.90 & 73.16 & 33.20 & 32.93 & 33.40 & 43.17 & 58.96\\
Depth-Trap & 72.55 & 43.52 & 51.14 & 51.19 & 54.60 & 79.83 & 44.80 & 49.39 & 37.80 & 52.95 & 60.80\\
OWL-Layer & 80.80 & 52.85 & 52.49 & 55.40 & 60.38 & 71.80 & 31.00 & 34.15 & 31.40 & 42.09 & 58.03\\
Routing-Freq & 85.37 & 60.11 & 56.43 & 62.75 & 66.16 & 77.71 & 19.80 & 9.15 & 12.20 & 29.71 & 54.27\\
HSP & 83.96 & 58.02 & 55.01 & 60.77 & 64.44 & 80.82 & 44.60 & 42.68 & 37.40 & 51.38 & 65.55\\
HARP & 85.43 & 59.05 & 56.51 & 60.99 & 65.50 & 81.88 & 49.80 & 49.39 & 42.20 & 55.82 & 68.68\\
\midrule\multicolumn{12}{l}{\textit{Qwen3.6, Channel-SP with Dense and REAP references}}\\
Dense & 98.31 & 89.86 & 87.13 & 89.09 & 91.10 & 96.51 & 94.80 & 95.73 & 80.00 & 91.76 & 100.00\\
REAP & 97.24 & 85.17 & 78.22 & 78.58 & 84.80 & 94.54 & 33.20 & 1.83 & 6.20 & 33.94 & 64.29\\
Uniform & 93.69 & 79.65 & 67.80 & 71.22 & 78.09 & 82.56 & 53.80 & 48.17 & 45.40 & 57.48 & 73.88\\
Depth-Trap & 90.50 & 69.77 & 60.93 & 58.60 & 69.95 & 84.84 & 57.40 & 46.34 & 38.40 & 56.75 & 68.78\\
OWL-Layer & 93.40 & 76.78 & 67.48 & 70.83 & 77.12 & 84.69 & 53.80 & 46.95 & 48.20 & 58.41 & 73.90\\
Routing-Freq & 94.87 & 83.59 & 74.51 & 71.74 & 81.18 & 89.31 & 45.20 & 10.37 & 19.00 & 40.97 & 66.29\\
HSP & 95.54 & 83.66 & 72.85 & 75.60 & 81.91 & 93.18 & 77.00 & 64.63 & 54.00 & 72.20 & 83.94\\
HARP & 95.57 & 83.39 & 74.03 & 74.88 & 81.97 & 93.48 & 76.20 & 71.34 & 58.60 & 74.91 & 85.50\\
\midrule\multicolumn{12}{l}{\textit{Qwen3.6, ENP calibrated on WikiText-2}}\\
Uniform & 89.85 & 78.63 & 67.32 & 61.24 & 74.26 & 63.91 & 22.00 & 15.24 & 23.80 & 31.24 & 57.50\\
Depth-Trap & 84.81 & 63.18 & 60.22 & 51.95 & 65.04 & 79.98 & 30.60 & 9.15 & 28.80 & 37.13 & 55.59\\
OWL-Layer & 90.02 & 76.29 & 66.06 & 60.47 & 73.21 & 63.15 & 24.40 & 17.68 & 23.40 & 32.16 & 57.38\\
TENP-Full & 88.61 & 75.06 & 69.77 & 59.70 & 73.28 & 87.04 & 18.60 & 0.61 & 7.20 & 28.36 & 55.02\\
HCA & 93.46 & 82.99 & 71.90 & 69.11 & 79.36 & 88.32 & 55.40 & 30.49 & 42.80 & 54.25 & 72.85\\
\bottomrule
\end{tabular*}
\caption{Task accuracy, group means and MRP (\%). HS, WG, GSM, M500 and HE denote HellaSwag, WinoGrande, GSM8K, MATH-500 and HumanEval. Dense is unpruned. REAP prunes whole experts using WikiText-2 calibration. The ENP rows share the Qwen3.6 reference.}
\label{tab:qwentasks}\label{tab:fulltaskgroups}
\par\vspace*{22pt}}}]
\section{Per-task performance}
\label{app:tasks}
\subsection{Eight-task results}
Table~\ref{tab:qwentasks} reports task accuracies at 50\% pruning of routed expert parameters (Figure~\ref{fig:placement}(a)). MRP averages the eight ratios of pruned to unpruned accuracy, expressed as percentages.
\subsection{Cross-task differences}
With Channel-SP fixed, HARP and Routing-Freq differ by less than one point on knowledge and commonsense but by over 26 points on mathematics and code on both Qwen models (Figure~\ref{fig:placement}(b)). Appendix~\ref{app:ci} reports paired intervals.

\section{Statistical significance}
\label{app:ci}
\subsection{Paired bootstrap protocol}
We match 31,382 examples by task and item across each pair of runs. For a task with $n$ items, let $n_-$, $n_0$, and $n_+$ count items where the first method alone fails, both methods agree on correctness, or the first method alone succeeds. A paired bootstrap draw for the accuracy difference is equivalent to drawing these three counts from a multinomial with $n$ trials and probabilities $(n_-,n_0,n_+)/n$. We draw independently within each task and retain the original task sizes. For MRP we divide by the fixed unpruned task accuracies before taking the macro-average. We use the 2.5th and 97.5th percentiles of 10,000 draws with seed 42. These are pointwise intervals.

\paragraph{Task groups.}
We resample each four-task group in Table~\ref{tab:qwentasks} separately using raw accuracy differences. On knowledge and commonsense, HARP minus Routing-Freq yields $-0.67$ points on Qwen3 (95\% CI $[-1.27,-0.05]$) and $+0.79$ on Qwen3.6 ($[0.19,1.38]$). On mathematics and code, the differences are $+26.10$ ($[23.63,28.64]$) and $+33.94$ ($[31.41,36.48]$), respectively.

\subsection{Pairwise comparisons}
Table~\ref{tab:paired} reports differences in MRP. We compute two-sided empirical $p$-values from the bootstrap distribution and report zero observed tail counts as $p<0.001$. Table~\ref{tab:anchorci} isolates the effect of anchoring at fixed widths.
\clearpage
\endgroup
\twocolumn[{
{\appendixTableSetup
\centering
\ts\setlength{\tabcolsep}{2pt}
\begin{tabular*}{\textwidth}{@{\extracolsep{\fill}}llllrrr@{}}
\toprule
Model & Pruned & Method & Comparator & $\Delta$MRP & 95\% CI & $p$\\
\midrule
Qwen3 & 25\% & HARP & CSP & $+2.27$ & $[1.29,3.25]$ & $<0.001$\\
 & 50\% & HARP & CSP & $+9.72$ & $[8.30,11.11]$ & $<0.001$\\
 & 50\% & HARP & HSP & $+3.13$ & $[1.98,4.29]$ & $<0.001$\\
 & 50\% & HARP & OWL-Layer & $+10.65$ & $[9.23,12.09]$ & $<0.001$\\
 & 50\% & HARP & Depth-Trap & $+7.88$ & $[6.55,9.20]$ & $<0.001$\\
 & 50\% & HARP & Five-tier & $+1.64$ & $[0.47,2.81]$ & $0.0066$\\
 & 50\% & HARP & Routing-Freq & $+14.41$ & $[12.99,15.86]$ & $<0.001$\\
 & 50\% & HCA + ENP & TENP-Full + ENP & $+11.73$ & $[10.36,13.13]$ & $<0.001$\\
 & 50\% & HCA + ENP & TENP-Binary + ENP & $+10.46$ & $[9.08,11.80]$ & $<0.001$\\
\midrule
Qwen3.6 & 25\% & HARP & CSP & $+2.52$ & $[1.62,3.43]$ & $<0.001$\\
 & 50\% & HARP & CSP & $+11.62$ & $[10.17,13.10]$ & $<0.001$\\
 & 50\% & HARP & HSP & $+1.56$ & $[0.39,2.74]$ & $0.0068$\\
 & 50\% & HARP & OWL-Layer & $+11.61$ & $[10.22,13.02]$ & $<0.001$\\
 & 50\% & HARP & Depth-Trap & $+16.72$ & $[15.26,18.24]$ & $<0.001$\\
 & 50\% & HARP & Five-tier & $+2.54$ & $[1.34,3.72]$ & $<0.001$\\
 & 50\% & HARP & Routing-Freq & $+19.21$ & $[17.79,20.62]$ & $<0.001$\\
 & 50\% & HCA + ENP & TENP-Full + ENP & $+17.83$ & $[16.43,19.23]$ & $<0.001$\\
 & 50\% & HCA + ENP & TENP-Binary + ENP & $+26.19$ & $[24.82,27.57]$ & $<0.001$\\
 & 50\% & HCA + W & TENP-Full + W & $+17.82$ & $[16.44,19.25]$ & $<0.001$\\
 & 50\% & HCA + W & TENP-Binary + W & $+36.20$ & $[34.78,37.66]$ & $<0.001$\\
\midrule
DeepSeek & 25\% & HARP & CSP & $+2.68$ & $[0.42,4.95]$ & $0.0210$\\
 & 50\% & HARP & CSP & $+0.36$ & $[-1.05,1.75]$ & $0.6114$\\
 & 50\% & HARP & OWL-Layer & $-0.34$ & $[-1.82,1.15]$ & $0.6610$\\
 & 50\% & HARP & Depth-Trap & $+2.33$ & $[0.88,3.81]$ & $0.0008$\\
 & 50\% & HARP & Five-tier & $+0.81$ & $[-0.64,2.26]$ & $0.2788$\\
\bottomrule
\end{tabular*}
\caption{Paired differences in MRP (percentage points). W denotes WandaStd. HARP uses Channel-SP. TENP comparisons use WikiText-2. Estimates use individual outcomes before rounding.}
\label{tab:paired}
\par}}]
\vspace*{5pt}
\section{Capacity allocation and diagnostics}
\label{app:allocation}
\subsection{Allocation and comparison policies}
\paragraph{Resolving ties.}
Consider a Qwen3 layer with $E=128$, $B_\ell=49{,}152$ and floor $\lfloor0.15E\rfloor=19$. Both $(19,90,19)$ and $(43,42,43)$ in high, middle, low order use all 49,152 channels. The latter has the smaller squared deviation from equal counts and wins the tie. The preference for balanced counts remains active even when the floor is zero. Remaining ties favor fewer wide experts, then fewer middle-tier experts. Table~\ref{tab:tiers} reports the resulting counts. Every layer retains at least one middle-tier expert.

\paragraph{Comparison policies.}
The five-width alternative maps within-layer Expert-SP ranks linearly to the allowed interval in 64-channel steps and adjusts counts to match the layer budget. Depth-Trap increases the target layer width linearly from $\kl$ to $\kh$, then rounds under the global constraint. For Routing-Freq in Section~\ref{sec:controls}, we sort experts by their WikiText-2 token counts and assign the sorted HCA widths to them.
\newpage
\vspace*{5pt}
\paragraph{TENP allocation.}
We implement the importance score of \citet{he2026tenp} on WikiText-2. With token representation $h_t$, expert output $\bar h_{et}$ and routing weight $g_{et}$ in a given layer, the score is
\begin{equation}
 I_e=\sum_t g_{et}\|\bar h_{et}\|_2\left(1-\cos(h_t,\bar h_{et})\right).
\end{equation}
TENP-Binary uses retention fraction $r_\ell=0.5$ in every layer. TENP-Full increases $r_\ell$ linearly from 0.375 to 0.625 and rounds the layer budgets to the exact global total. We leave the top $\operatorname{round}(r_\ell E/2)$ experts at full width. The remaining experts share the rest of the layer budget as evenly as possible, with leftover channels assigned in order of importance. The median within-layer rank correlation of $I_e$ with token counts is 0.987 on Qwen3 and 0.979 on Qwen3.6. For Expert-SP the corresponding values are 0.313 and 0.239.
\twocolumn[{
{\appendixTableSetup
\centering\ts\setlength{\tabcolsep}{2pt}
\begin{tabular*}{\linewidth}{@{\extracolsep{\fill}}lrrrrr@{}}
\toprule
Model & Experts & Widths & Counts & Middle (min/med/max) & Empty\\
\midrule
Qwen3 & 6,144 & 256/384/512 & 2,051/2,042/2,051 & 42/43/43 & 0/48\\
Qwen3.6 & 10,240 & 128/256/384 & 3,481/3,278/3,481 & 37/86/86 & 0/40\\
DeepSeek & 1,664 & 576/704/832 & 549/566/549 & 21/22/22 & 0/26\\
\bottomrule
\end{tabular*}
\caption{HCA at 50\% pruning with $\Delta=128$. Widths and global counts run from narrow to wide. The last columns summarize middle-tier counts per layer and the fraction of layers with an empty middle tier.}
\label{tab:tiers}
\par}\par\medskip
{\appendixTableSetup
\centering\ts
\begin{tabular*}{\textwidth}{@{\extracolsep{\fill}}llrrrrrr@{}}
\toprule
& & \multicolumn{3}{c}{WikiText-2 test} & \multicolumn{3}{c}{C4 held-out}\\
\cmidrule(lr){3-5}\cmidrule(l){6-8}
Model & Setting & PPL & KL & Agree (\%) & PPL & KL & Agree (\%)\\
\midrule
Qwen3 & Dense & 7.23 & 0 & 100 & 13.06 & 0 & 100\\
 & Default & 17.35 & 1.082 & 58.94 & 30.07 & .979 & 55.73\\
 & $\gamma=1$ & 17.36 & 1.084 & 58.98 & 30.09 & .980 & 55.54\\
 & $\gamma=4$ & 17.25 & 1.073 & 59.07 & 29.88 & .971 & 55.69\\
 & $\eta=0$ & 17.35 & 1.082 & 58.94 & 30.07 & .979 & 55.73\\
 & $\eta=0.30$ & 17.35 & 1.083 & 58.79 & 30.10 & .980 & 55.62\\
 & $\Delta=64$ & 18.79 & 1.180 & 56.83 & 32.14 & 1.061 & 53.54\\
\midrule
Qwen3.6 & Dense & 6.80 & 0.000 & 100.00 & 11.44 & 0.000 & 100.00\\
 & Default & 11.04 & 0.623 & 67.67 & 18.30 & 0.508 & 67.68\\
 & $\gamma=1$ & 11.09 & 0.629 & 67.38 & 18.41 & 0.517 & 67.38\\
 & $\gamma=4$ & 10.76 & 0.611 & 67.74 & 18.00 & 0.489 & 68.09\\
 & $\eta=0$ & 11.08 & 0.622 & 67.66 & 18.38 & 0.514 & 67.37\\
 & $\eta=0.30$ & 11.04 & 0.622 & 67.72 & 18.19 & 0.507 & 67.57\\
 & $\Delta=64$ & 11.68 & 0.687 & 65.83 & 19.39 & 0.564 & 65.91\\
\bottomrule
\end{tabular*}
\caption{Language modeling sweep at 50\% pruning. Lower perplexity (PPL) and KL and higher top-one agreement with the unpruned teacher indicate better text fidelity. Each row changes only the indicated parameter.}
\label{tab:grid}
\par}\par\medskip
{\appendixTableSetup
\centering\ts\setlength{\tabcolsep}{2pt}
\begin{tabular*}{\textwidth}{@{\extracolsep{\fill}}lrlrrrr@{}}
\toprule
Model & $L\times E$ & First FFN & Layer-SP range & Layer CV & Expert CV & CSP / HSP / HCA\\
\midrule
Qwen3 & $48\times128$ & MoE & 1.5875--1.7409 & .0135 & .0150 & 59.0 / 65.6 / 68.7\\
Qwen3.6 & $40\times256$ & MoE & 1.5829--2.7268 & .1095 & .0261 & 73.9 / 83.9 / 85.5\\
DeepSeek & $26\times64$ & Dense & 1.5773--1.5933 & .0023 & .0041 & 37.2 / 36.4 / 37.6\\
\bottomrule
\end{tabular*}
\caption{Allocation scores and MRP at 50\% pruning. Layer CV describes variation in Layer-SP across routed layers. Expert CV summarizes variation in Expert-SP within layers. The first dense feed-forward network in DeepSeek is excluded from the routed budget.}
\label{tab:dispersion}
\par}}]
\subsection{Sensitivity to the allocation parameters}
\label{app:grid}

We vary one parameter at a time around $(\gamma,\eta,\Delta)=(2,0.15,128)$ and evaluate next-token prediction on data separate from the eight tasks. Perplexity uses non-overlapping 2,048-token windows, 145 from WikiText-2 test and 64 from C4 after skipping the first 25,000 source rows. KL and top-one agreement use the first 512 predictions from each of the first 32 windows per corpus. We use BF16 forward passes and normalize logits in float32. On Qwen3.6 we use the deterministic native PyTorch forward pass for both the sweep and interventions. For the teacher's top-128 set $A$ at one position, with teacher distribution $P$ and student distribution $Q$, let $P_{\bar A}=1-\sum_{i\in A}P_i$ and define $Q_{\bar A}$ analogously. We compute
\begin{equation}
 \sum_{i\in A}P_i\log(P_i/Q_i) + P_{\bar A}\log(P_{\bar A}/Q_{\bar A}) .
\end{equation}
We average over 16,384 predictions per corpus.
Increasing $\Delta$ from 64 to 128 improves all 12 measurements across both models and corpora (Table~\ref{tab:grid}). Perplexity drops by 0.64--2.07 and top-one agreement rises by 1.8--2.2 percentage points. Variations in $\gamma$ and $\eta$ have smaller effects, with $\gamma=4$ yielding modest additional improvements in text fidelity.

\paragraph{Tier spacing on DeepSeek.}
At 50\% pruning, doubling $\Delta$ from 128 to 256 increases $\Delta/\km$ from 18.2\% to 36.4\%. With Channel-SP fixed, MRP changes from 37.60\% to 37.65\% (difference $+0.05$ points, paired 95\% CI $[-1.54,1.65]$).

\twocolumn[{
{\appendixTableSetup
\centering
\small
\begin{tabular*}{\linewidth}{@{\extracolsep{\fill}}lrrrr@{}}
\toprule
& \multicolumn{2}{c}{Qwen3} & \multicolumn{2}{c}{Qwen3.6}\\
\cmidrule(lr){2-3}\cmidrule(l){4-5}
Intervention or allocation & WikiText-2 & C4 & WikiText-2 & C4\\
\midrule
\multicolumn{5}{l}{\emph{Prune half the channels in the selected expert group only}}\\
High Expert-SP & 0.358 & 0.279 & 0.288 & 0.176\\
Middle Expert-SP & 0.241 & 0.236 & 0.225 & 0.191\\
Low Expert-SP & 0.175 & 0.126 & 0.141 & 0.108\\
High routing frequency & 0.811 & 0.581 & 0.581 & 0.323\\
Low routing frequency & 0.027 & 0.058 & 0.031 & 0.065\\
\midrule
\multicolumn{5}{l}{\emph{Prune 50\% of channels globally}}\\
Depth-Trap & 1.374 & 1.310 & 0.831 & 0.771\\
Uniform (CSP) & 1.287 & 1.153 & 0.782 & 0.640\\
Routing-Freq & \textbf{0.747} & \textbf{0.718} & \textbf{0.413} & \textbf{0.417}\\
HARP HCA ($\Delta=128$) & 1.082 & 0.979 & 0.623 & 0.508\\
HARP-ReversedExpert & 1.520 & 1.328 & 1.120 & 0.871\\
\bottomrule
\end{tabular*}
\caption{Held-out KL divergence for the interventions in Figure~\ref{fig:interventions} and the full allocation comparisons. We fix Channel-SP rankings and evaluate $32\times512$ predictions per corpus. Each intervention group contains $\lfloor E/3\rfloor$ experts per layer.}
\label{tab:fullkl}
\par}}]
\subsection{Layer and expert interventions}
\label{app:diagnostics}

Table~\ref{tab:dispersion} summarizes the allocation signals. To measure layer sensitivity, we prune half the channels in one layer with Channel-SP and leave the other layers unchanged. For expert interventions, we instead select one group in each layer and halve only its expert widths. Table~\ref{tab:fullkl} compares the resulting KL values with those from full-model pruning.
\paragraph{Boundary layers.}
On Qwen3, pruning half the channels in the first or last MoE layer alone induces $2.3\times$ or $7.4\times$ the median layer-wise KL divergence, respectively, averaged across WikiText-2 and C4. Layer sensitivity is consistent across corpora ($\rho=0.942$).

\subsection{Expert assignment at fixed widths}
\label{app:assignment}
On Qwen3.6 at 50\% pruning, we permute HCA's final widths within each layer, preserving all layer budgets and tier counts. We either shuffle widths at random (seeds 17, 29 and 43) or assign the widest tiers to experts with the lowest Expert-SP. Each expert retains its top channels under the original Channel-SP ranking.

\begin{table}[ht]
\centering
\small
\setlength{\tabcolsep}{2pt}
\begin{tabular*}{\columnwidth}{@{\extracolsep{\fill}}lrrr@{}}
\toprule
Assignment & K\&C & M\&C & MRP\\
\midrule
Uniform & 78.09 & 57.48 & 73.88\\
\midrule
Routing-Freq & 81.18 & 40.97 & 66.29\\
Random widths & 75.08 & 50.85 & $68.45\pm6.03$\\
Reversed & 58.10 & 22.16 & 43.80\\
Expert-SP & \textbf{81.97} & \textbf{74.91} & \textbf{85.50}\\
\bottomrule
\end{tabular*}
\caption{Expert assignment on Qwen3.6 (\%). K\&C and M\&C are mean accuracies for knowledge and commonsense and for mathematics and code. Only the uniform reference changes the width distribution. For random assignments, we report means over three permutations and the sample standard deviation of MRP.}
\label{tab:assignment}
\end{table}

HARP outperforms each random assignment on all eight tasks (Table~\ref{tab:assignment}). Its MRP exceeds the random mean by 17.06 points (95\% CI $[15.79,18.33]$) and the reversed assignment by 41.71 points ($[40.12,43.27]$). For the random mean, we apply Appendix~\ref{app:ci}'s bootstrap to the empirical distribution of per-item differences between HARP's correctness and mean correctness across the three fixed permutations. The interval captures item sampling uncertainty conditional on these permutations.

\section{Calibration sensitivity and rank anchoring}
\label{app:corpus}
\subsection{Channel scoring and rank stability}

\paragraph{Structured Wanda.}
For a token routed to expert $e$, the output associated with channel $c$ is $m_c(x)W_d[:,c]$. Its root-mean-square magnitude over routed tokens is exactly $\|W_d[:,c]\|_2\operatorname{RMS}(m_c)$, which defines WandaStd. Both gate and up projections contribute through $m_c(x)$.

\paragraph{Rank normalization.}
Channel-SP and calibration-based scores operate on different scales. Normalizing their ranks gives both signals equal weight without introducing a mixing coefficient.

\paragraph{Cross-corpus overlap.}
For sets $A$ and $B$ selected on two corpora, the Jaccard index is $|A\cap B|/|A\cup B|$. Each pair contributes observations for experts visited on both corpora. We pool all six pairs. Table~\ref{tab:overlap} reports the mean overlap before and after anchoring.
\twocolumn[{
{\appendixFigureSetup
\includegraphics[width=.91\linewidth]{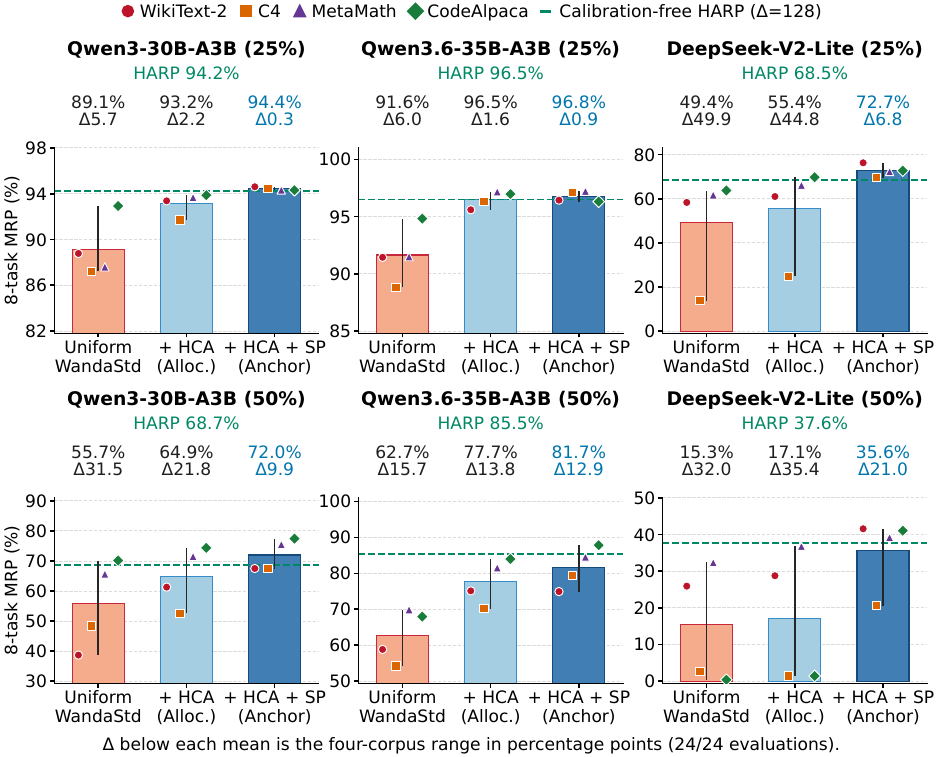}
\caption{WandaStd across four calibration corpora. Bars show mean MRP, dots show individual corpus scores, and whiskers span the observed range. Dashed lines mark calibration-free HARP.}
\label{fig:corpora-full}
\par}}]
\begin{table}[t]
\centering
\ts\renewcommand{\arraystretch}{1.32}\setlength{\tabcolsep}{1.5pt}
\begin{tabular*}{\linewidth}{@{\extracolsep{\fill}}lrr@{}}
\toprule
Model & WandaStd & WandaStd + Anchor\\
\midrule
Qwen3 & 0.445 & 0.594\\
Qwen3.6 & 0.434 & 0.584\\
DeepSeek & 0.351 & 0.513\\
\bottomrule
\end{tabular*}
\caption{Mean pairwise Jaccard similarity of the top 50\% of channels selected across four calibration corpora.}
\label{tab:overlap}
\end{table}
\subsection{Results by calibration corpus}

Table~\ref{tab:corpus} expands the WandaStd and ENP entries of Table~\ref{tab:main}. The range is the largest minus the smallest of the four MRP values, computed before display rounding. Each comparison fixes the model, pruning fraction and scorer. The final two rows of each block use the same width matrix. Figure~\ref{fig:corpora-full} shows the WandaStd results for both pruning budgets.

\newpage
\section{Execution and reproducibility}
\label{app:hardware}
\subsection{Models and evaluation}

\paragraph{Model architectures.}
Qwen3 has 48 MoE layers with 128 routed experts of width 768 per layer. Qwen3.6 combines Gated DeltaNet and attention across 40 layers with 256 routed experts of width 512 per layer. Both activate eight routed experts per token. DeepSeek-V2-Lite-Chat has 26 MoE layers, each with two shared experts and 64 routed experts of width 1,408. Each token activates six of the 64.

\paragraph{Task evaluation.}
We evaluate the eight tasks with EvalScope and vLLM on one NVIDIA H20 (96\,GiB) using BF16 weights, a maximum sequence length of 8,192, and greedy decoding with seed 42. We check the exact global budget and 64-channel alignment before exporting the Qwen checkpoints. On Qwen3.6 we use the Triton implementation of Gated DeltaNet prefill and disable fusion of all-reduce with RMS normalization. The language modeling experiments use separate forward passes with teacher logits as described in Appendix~\ref{app:grid}.
\twocolumn[{
{\appendixTableSetup
\centering\ts\renewcommand{\arraystretch}{1.22}\setlength{\tabcolsep}{1.8pt}
\begin{tabular*}{\textwidth}{@{\extracolsep{\fill}}lllrrrrrrrrrr@{}}
\toprule
& & & \multicolumn{5}{c}{WandaStd} & \multicolumn{5}{c}{ENP}\\
\cmidrule(lr){4-8}\cmidrule(l){9-13}
Model & Pruned & Allocation & WT & C4 & MM & CA & Range & WT & C4 & MM & CA & Range\\
\midrule
Qwen3 & 25\% & Uniform & 88.78 & 87.22 & 87.62 & 92.93 & 5.7 & 89.6 & 86.2 & 89.4 & 92.1 & 5.9 \\
 &  & HCA & 93.38 & 91.72 & 93.68 & 93.87 & 2.2 & 92.7 & 92.3 & 93.7 & 93.8 & 1.6 \\
 &  & HCA + anchor & 94.61 & 94.45 & 94.34 & 94.30 & 0.3 & 93.5 & 94.4 & 94.4 & 94.1 & 0.9 \\
\midrule
Qwen3 & 50\% & Uniform & 38.67 & 48.36 & 65.65 & 70.16 & 31.5 & 49.2 & 43.0 & 64.7 & 66.4 & 23.4 \\
 &  & HCA & 61.30 & 52.59 & 71.51 & 74.36 & 21.8 & 60.0 & 56.9 & 70.5 & 72.9 & 16.0 \\
 &  & HCA + anchor & 67.50 & 67.53 & 75.53 & 77.42 & 9.9 & 66.4 & 65.5 & 74.7 & 73.9 & 9.1 \\
\midrule
Qwen3.6 & 25\% & Uniform & 91.45 & 88.81 & 91.51 & 94.83 & 6.0 & 91.3 & 90.6 & 91.6 & 93.7 & 3.0 \\
 &  & HCA & 95.60 & 96.34 & 97.17 & 96.97 & 1.6 & 96.1 & 95.9 & 97.5 & 96.4 & 1.7 \\
 &  & HCA + anchor & 96.44 & 97.13 & 97.22 & 96.31 & 0.9 & 96.2 & 96.6 & 97.9 & 96.8 & 1.7 \\
\midrule
Qwen3.6 & 50\% & Uniform & 58.83 & 54.23 & 69.91 & 67.94 & 15.7 & 57.5 & 52.0 & 68.8 & 64.2 & 16.8 \\
 &  & HCA & 75.12 & 70.19 & 81.56 & 84.00 & 13.8 & 72.9 & 66.7 & 81.5 & 84.8 & 18.1 \\
 &  & HCA + anchor & 74.92 & 79.39 & 84.60 & 87.85 & 12.9 & 83.6 & 77.1 & 86.5 & 87.4 & 10.3 \\
\midrule
DeepSeek & 25\% & Uniform & 58.30 & 13.82 & 61.76 & 63.71 & 49.9 & 56.9 & 62.3 & 60.7 & 61.4 & 5.4 \\
 &  & HCA & 60.98 & 24.91 & 66.16 & 69.74 & 44.8 & 55.7 & 65.7 & 62.1 & 64.2 & 10.1 \\
 &  & HCA + anchor & 76.26 & 69.49 & 72.34 & 72.72 & 6.8 & 69.3 & 69.0 & 68.6 & 66.2 & 3.1 \\
\midrule
DeepSeek & 50\% & Uniform & 25.93 & 2.66 & 32.39 & 0.38 & 32.0 & 11.3 & 31.7 & 36.8 & 3.9 & 32.9 \\
 &  & HCA & 28.76 & 1.39 & 36.82 & 1.42 & 35.4 & 10.6 & 33.4 & 38.3 & 5.3 & 33.0 \\
 &  & HCA + anchor & 41.58 & 20.58 & 39.22 & 41.06 & 21.0 & 35.5 & 37.1 & 39.4 & 35.0 & 4.4 \\
\bottomrule
\end{tabular*}
\caption{MRP (\%) on the eight tasks following calibration on WikiText-2 (WT), C4, MetaMath (MM), or CodeAlpaca (CA). Ranges are in percentage points. Each corpus supplies 128 sequences of 2,048 tokens.}
\label{tab:corpus}
\par}\par\bigskip
{\appendixTableSetup
\centering\ts\setlength{\tabcolsep}{2pt}
\renewcommand{\arraystretch}{1.22}\begin{tabular*}{\textwidth}{@{\extracolsep{\fill}}llcccc@{}}
\toprule
Model & Pruned & WikiText-2 & C4 & MetaMath & CodeAlpaca\\
\midrule
Qwen3 & 25\% & $+1.23\,[0.27,2.19]$ & $+2.73\,[1.59,3.87]$ & $+0.66\,[-0.33,1.63]$ & $+0.43\,[-0.37,1.24]$ \\
Qwen3 & 50\% & $+6.20\,[4.73,7.69]$ & $+14.94\,[13.46,16.42]$ & $+4.01\,[2.57,5.45]$ & $+3.06\,[1.82,4.31]$ \\
\midrule
Qwen3.6 & 25\% & $+0.84\,[-0.08,1.75]$ & $+0.80\,[-0.02,1.62]$ & $+0.06\,[-0.86,0.97]$ & $-0.66\,[-1.47,0.12]$ \\
Qwen3.6 & 50\% & $-0.20\,[-1.54,1.12]$ & $+9.20\,[7.68,10.75]$ & $+3.04\,[1.67,4.38]$ & $+3.85\,[2.64,5.05]$ \\
\midrule
DeepSeek & 25\% & $+15.28\,[12.67,17.93]$ & $+44.58\,[42.04,47.17]$ & $+6.18\,[3.66,8.69]$ & $+2.98\,[0.15,5.79]$ \\
DeepSeek & 50\% & $+12.82\,[11.41,14.23]$ & $+19.19\,[18.42,19.97]$ & $+2.40\,[0.73,4.10]$ & $+39.64\,[38.29,41.09]$ \\
\bottomrule
\end{tabular*}
\caption{Change in MRP from adding the anchor to HCA with WandaStd, in percentage points with paired 95\% confidence intervals. All comparisons fix the width matrix.}
\label{tab:anchorci}
\par}}]
\subsection{Packed-ragged inference}

\paragraph{Packed experts.}
Our \emph{HSPHopperExperts} backend for SM90 packs each layer into contiguous storage. Offsets and widths determine the matrices passed to the CUTLASS/CuTe grouped operations. Packed storage preserves the exact number of retained channels in Eq.~\ref{eq:budget} without padding experts to a common width.

\newpage
\paragraph{Scheduling.}
For up to four tokens on Qwen3 or eight on Qwen3.6, we process token--expert pairs directly. We group tokens by expert for larger steps, using Triton up to 32 tokens and CUTLASS beyond that.

\subsection{Latency and memory usage}
Table~\ref{tab:latency} reports median latencies over 30 runs after 20 warm-up iterations. We use 2,048 input tokens and 128 output tokens per request. Compared with the unpruned models, HARP reduces loading memory by 26.94\,GiB on Qwen3 and 29.96\,GiB on Qwen3.6.

\twocolumn[{
{\appendixTableSetup
\centering\ts\setlength{\tabcolsep}{1pt}
\begin{tabular*}{\textwidth}{@{\extracolsep{\fill}}llrlrrrrr@{}}
\toprule
Model & Method & \shortstack{Load Mem.\\(GiB)} & Metric & $B=1$ & $B=2$ & $B=4$ & $B=8$ & $B=16$\\
\midrule
Qwen3 & Dense & 56.93 & TTFT & 121.1 & 239.7 & 436.6 & 833.0 & 1623.2 \\
 &  & & E2E & 0.751 & 0.964 & 1.429 & 2.019 & 3.142 \\
 &  & & TPOT & 4.96 & 5.70 & 7.81 & 9.34 & 11.96 \\
\addlinespace[3pt]
 & AIMER & 29.92 & TTFT & 114.9 (1.05$\times$) & 226.4 (1.06$\times$) & 422.6 (1.03$\times$) & 817.1 (1.02$\times$) & 1604.3 (1.01$\times$) \\
 &  & & E2E & 0.740 (1.01$\times$) & 0.961 (1.00$\times$) & 1.314 (1.09$\times$) & 1.936 (1.04$\times$) & 2.953 (1.06$\times$) \\
 &  & & TPOT & 4.92 & 5.78 & 7.02 & 8.81 & 10.62 \\
\addlinespace[3pt]
 & Uniform & 29.93 & TTFT & 88.3 (1.37$\times$) & 173.6 (1.38$\times$) & 318.9 (1.37$\times$) & 610.3 (1.36$\times$) & 1189.1 (1.37$\times$) \\
 &  & & E2E & 0.665 (1.13$\times$) & 0.769 (1.25$\times$) & 1.073 (1.33$\times$) & 1.540 (1.31$\times$) & 2.300 (1.37$\times$) \\
 &  & & TPOT & 4.54 & 4.69 & 5.94 & 7.32 & 8.75 \\
\addlinespace[3pt]
 & HARP & 29.99 & TTFT & 100.1 (1.21$\times$) & 196.2 (1.22$\times$) & 357.9 (1.22$\times$) & 681.2 (1.22$\times$) & 1317.8 (1.23$\times$) \\
 &  & & E2E & 0.688 (1.09$\times$) & 0.818 (1.18$\times$) & 1.182 (1.21$\times$) & 1.799 (1.12$\times$) & 2.659 (1.18$\times$) \\
 &  & & TPOT & 4.63 & 4.90 & 6.49 & 8.80 & 10.56 \\
\midrule
Qwen3.6 & Dense & 65.53 & TTFT & 138.6 & 273.1 & 457.1 & 824.3 & 1552.5 \\
 &  & & E2E & 0.764 & 0.959 & 1.307 & 2.016 & 2.990 \\
 &  & & TPOT & 4.93 & 5.40 & 6.70 & 9.38 & 11.32 \\
\addlinespace[3pt]
 & AIMER & 35.51 & TTFT & 120.9 (1.15$\times$) & 238.9 (1.14$\times$) & 419.7 (1.09$\times$) & 784.9 (1.05$\times$) & 1509.9 (1.03$\times$) \\
 &  & & E2E & 0.739 (1.03$\times$) & 0.918 (1.04$\times$) & 1.260 (1.04$\times$) & 1.715 (1.18$\times$) & 2.716 (1.10$\times$) \\
 &  & & TPOT & 4.87 & 5.35 & 6.62 & 7.33 & 9.50 \\
\addlinespace[3pt]
 & Uniform & 35.53 & TTFT & 106.7 (1.30$\times$) & 209.2 (1.31$\times$) & 364.0 (1.26$\times$) & 673.1 (1.22$\times$) & 1284.7 (1.21$\times$) \\
 &  & & E2E & 0.689 (1.11$\times$) & 0.812 (1.18$\times$) & 1.085 (1.20$\times$) & 1.623 (1.24$\times$) & 2.429 (1.23$\times$) \\
 &  & & TPOT & 4.59 & 4.75 & 5.68 & 7.48 & 9.01 \\
\addlinespace[3pt]
 & HARP & 35.57 & TTFT & 110.4 (1.26$\times$) & 216.3 (1.26$\times$) & 381.2 (1.20$\times$) & 714.0 (1.15$\times$) & 1373.9 (1.13$\times$) \\
 &  & & E2E & 0.750 (1.02$\times$) & 0.865 (1.11$\times$) & 1.132 (1.15$\times$) & 1.693 (1.19$\times$) & 2.632 (1.14$\times$) \\
 &  & & TPOT & 5.04 & 5.11 & 5.91 & 7.71 & 9.91 \\
\bottomrule
\end{tabular*}
\caption{H20 latency and memory at 50\% pruning. Load Mem. denotes GPU memory used during model loading, as reported by vLLM before KV-cache allocation. MRP scores for Dense, AIMER, Uniform and HARP are 100.0, 71.8, 59.0 and 68.7 on Qwen3 and 100.0, 72.4, 73.9 and 85.5 on Qwen3.6. We report time to first token (TTFT, ms), end-to-end latency (E2E, s) and time per output token (TPOT, ms). Parentheses show speedups over the corresponding unpruned model. Each prompt has 2,048 tokens and each output has 128 tokens.}
\label{tab:latency}
\par}}]
\section{Statistical Interpretations of Weight Concentration}
\label{app:concentration}

\subsection{Effective Support Interpretation}
For a nonzero weight vector $\Theta=(\theta_1,\ldots,\theta_N)$, normalize the absolute weights to obtain a probability distribution over coordinates. Define its effective support size by
\begin{equation}
 p_i=\frac{|\theta_i|}{\|\Theta\|_1},\qquad
 N_{\mathrm{eff}}=\frac{1}{\sum_{i=1}^N p_i^2}.
\end{equation}
Since $\sum_i p_i^2=\|\Theta\|_2^2/\|\Theta\|_1^2$, Eq.~\ref{eq:sp} gives
\begin{equation}
 \SP(\Theta)=\frac{N}{N_{\mathrm{eff}}}.
\end{equation}
If $k$ coordinates have equal nonzero magnitude and the rest are zero, then $N_{\mathrm{eff}}=k$ and $\SP(\Theta)=N/k$. For fixed $N$, a higher score corresponds to a smaller effective support.

\newpage
\subsection{Relative Fluctuation Under Random Thinning}
Retain each coordinate independently with probability $q\in(0,1]$. The retained absolute weight mass is
\begin{equation}
 Z_q=\sum_{i=1}^N m_i|\theta_i|,\qquad
 m_i\sim\operatorname{Bernoulli}(q).
\end{equation}
Independence gives
\begin{align}
 \mathbb{E}[Z_q] &= q\|\Theta\|_1,\\
 \operatorname{Var}(Z_q) &= q(1-q)\|\Theta\|_2^2.
\end{align}
Dividing by the squared mean yields
\begin{equation}
 \frac{\operatorname{Var}(Z_q)}{\mathbb{E}[Z_q]^2}
 =\frac{1-q}{qN}\SP(\Theta).
\end{equation}
This interpretation characterizes fluctuations in retained weight mass under random coordinate removal. HARP performs deterministic structured pruning, and we empirically evaluate the usefulness of this concentration statistic for capacity allocation in Section~\ref{sec:mechanism}.

\end{document}